%% file: main.tex
\documentclass[11pt, copyright, logo, secondlogo]{template/lark}
\usepackage[authoryear, sort&compress, round]{natbib}
\usepackage{bbm}
\usepackage{enumitem}
\setlist{nosep}
\usepackage{xspace}
\usepackage{graphicx}
\usepackage{tabularx}
\usepackage{booktabs}
\usepackage{subcaption}
\usepackage{xcolor}
\usepackage{hyperref}
\usepackage{verbatim}
\usepackage{float}
\usepackage{cleveref}
\usepackage{wrapfig}
\usepackage{makecell}
\usepackage{multirow}
\usepackage{fancyvrb}
\usepackage[normalem]{ulem}
\usepackage{url}
\usepackage{tcolorbox}
\usepackage{listings}
\tcbuselibrary{listings,skins,breakable}
\usepackage[utf8]{inputenc}
\usepackage{seqsplit}

\input{math_commands.tex}

\title{%
  \parbox{\linewidth}{%
    \centering
    \includegraphics[height=1.2cm]{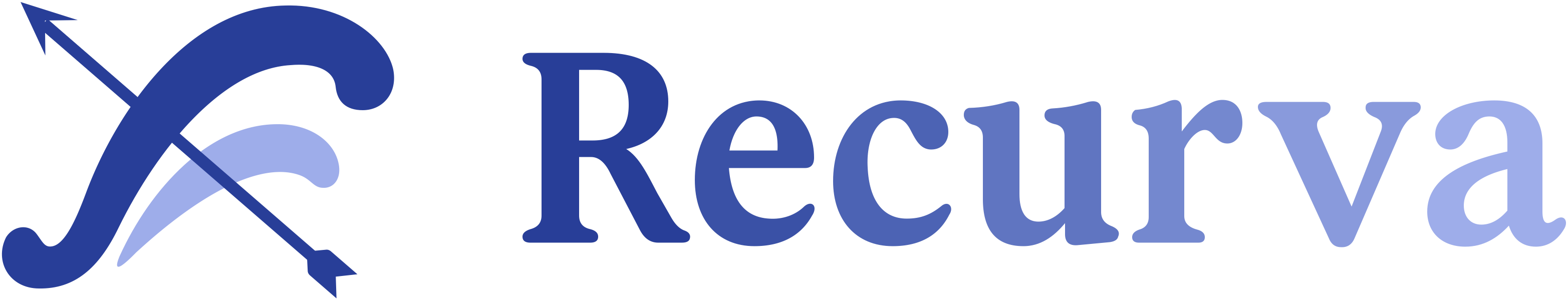}\\[0.3em]
    \resizebox{\linewidth}{!}{%
      Explicit Recursive Self-Improvement via Nested Loops%
    }\par
  }%
}

\runningtitle{Recurva: Explicit Recursive Self-Improvement via Nested Loops}

\author[1$^*$]{Yilong Xu}
\author[1,2$^*$]{Zilin Wang}
\author[1$^*$]{Hangyu Ran}
\author[1$^*$]{Shuangjie Fan}
\author[1,2$^*$]{Zhuang Yu}
\author[1]{Minrui Xu}
\author[1]{Jiaqi Yuan}
\author[3]{Haochen Tan}
\author[4]{Zhong-Zhi Li}
\author[5]{Chang Shu}
\author[6]{Zihao Zhou}
\author[7]{Xiao Liang}
\author[4]{Shiyu Ni}
\author[2]{Jingzhe Zhu}
\author[2]{Shijie Zhang}
\author[2$^{\dag}$]{Qingqing Sun}
\author[5$^{\dag}$]{Yinhong Liu}
\author[1,8$^{\dag}$]{Zhijiang Guo}

\affil[1]{LARK, HKUST(GZ)}
\affil[2]{Ant International}
\affil[3]{CityU}
\affil[4]{UCAS}
\affil[5]{University of Cambridge}
\affil[6]{\mbox{University of Liverpool}}
\affil[7]{UCLA}
\affil[8]{HKUST}

\correspondingauthor{Zhijiang Guo (zhijiangguo@hkust-gz.edu.cn); Yinhong Liu (williamliuyinhong@gmail.com); Qingqing Sun (felix.sqq@ant-intl.com)}
\githubpage{https://github.com/LARK-AI-Lab/Recurva}

\begin{abstract}

Recursive self-improvement (RSI) promises AI systems that strengthen not only their task performance, but also the mechanism that produces subsequent improvements. In practice, however, this recursive effect is rarely explicit: task gains alone cannot distinguish a better system from a better improver, gains are hard to attribute when system states, tasks, and budgets vary, and feedback consumed during optimization can mask poor generalization. We introduce \textbf{Recurva}, an infrastructure for designing, executing, debugging, and auditing RSI algorithms. At its core is an algorithm-independent \emph{nested-loops} protocol: each layer encapsulates a self-contained self-improvement loop, while an outer layer optimizes the improvement mechanism beneath it and evaluates each candidate by executing that inner loop. Recurva realizes this protocol through modular loop layers that separate method-visible feedback ($X$) from sealed held-out evaluation ($Y$), paired with cross-layer nesting policies, hierarchical resource accounting, immutable snapshots, and persistent event logs. As a case study, we instantiate Harness$^2$, a two-layer harness-improvement algorithm, on Recurva: it raises the reproduction rate on CyberGym from $28.47\%$ to $42.87\%$, yet yields no significant gain on Harvey LAB, where objective online feedback is absent and baseline headroom is scarce. A/B testing a held-out retention rule reveals that the filtering threshold falls within measurement noise and inner-loop updates overfit visible feedback without generalizing to held-out tasks, illustrating how Recurva turns RSI from an implicit aspiration into an explicit, diagnosable experiment. Recurva will be open-sourced to support systematic and transparent RSI research.

\end{abstract}

\begin{document}
\maketitle

\input{sections/1-introduction}

\input{sections/2-preliminary}

\input{sections/3-protocol}

\input{sections/4-architecture}

\input{sections/5-experiment}

\input{sections/6-discussion}

\input{sections/7-conclusion}

\clearpage 

\bibliography{references}
\bibliographystyle{abbrvnat}

\clearpage

\input{sections/appendix}

\end{document}

%% file: math_commands.tex
\usepackage{amsmath,amsfonts,bm}

\def\eqref#1{equation~\ref{#1}}

\def\1{\bm{1}}

\DeclareMathAlphabet{\mathsfit}{\encodingdefault}{\sfdefault}{m}{sl}
\SetMathAlphabet{\mathsfit}{bold}{\encodingdefault}{\sfdefault}{bx}{n}



%% file: sections/1-introduction.tex
\section{Introduction}
\label{sec:introduction}

\textbf{Self-Improvement} enables an AI system to iteratively refine its behavior through feedback, for instance by updating prompts, model weights, or the surrounding agent harness~\citep{robeyns2025selfimprovingcodingagent,zhang2026darwingodelmachineopenended,zhang2026agenticcontextengineeringevolving,zhao2025absolutezeroreinforcedselfplay}. However, evolving task performance with a fixed improvement procedure may yield diminishing returns. In contrast, \textbf{Recursive Self-Improvement (RSI)} extends this process by allowing improvements to strengthen the mechanism that produces subsequent improvements~\citep{favaro2026recursive,zhang2026hyperagents,zou2026data, srikanth2026recursiveselfimprovementairesearch}. Its core promise lies in enhancing not only what an AI system can achieve, but also its capacity to improve itself over time.

\begin{figure}[t]
    \centering
    \includegraphics[width=\linewidth]{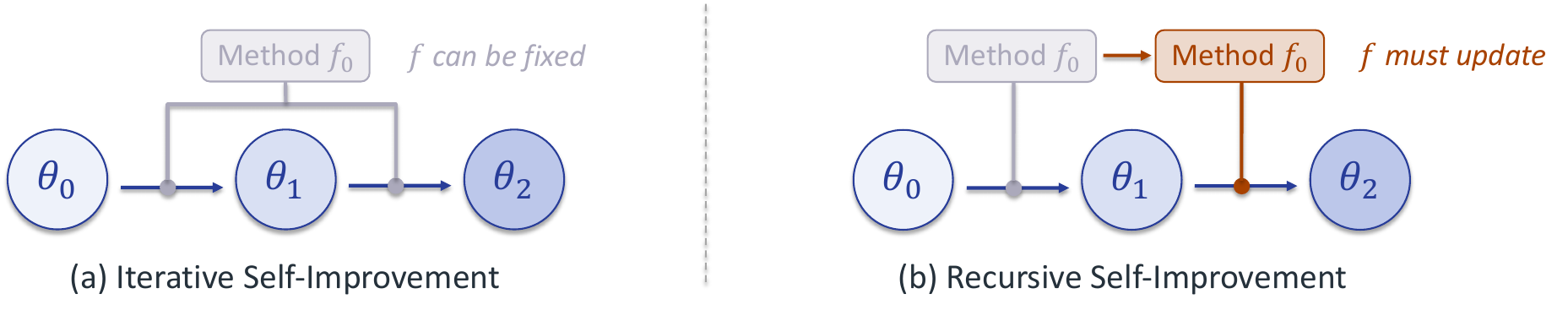}
    \caption{Iterative vs. Recursive Self-Improvement. $\theta$ can be the mutable state of an AI system.}
    \label{fig:protocol}
\end{figure}

Existing self-improvement approaches provide increasingly capable ways to search, evaluate, and retain modifications, yet most of their recursive effects typically remain implicit. Specifically, the recursive definition central to RSI is neither guaranteed by the algorithm nor directly observable, risking \emph{pseudo-RSI}. This creates three methodological challenges for developing RSI: (i) task performance alone does not distinguish a better system from a better improvement mechanism; (ii) observed gains are hard to attribute when system states, tasks, and budgets vary; and (iii) feedback used during optimization can mask generalization to held-out tasks. Therefore, studying the ``R'' in RSI requires explicit control over what improves, how it improves, and how the resulting gains are evaluated.

\begin{wrapfigure}{r}{0.4\textwidth}
    \centering
    \includegraphics[width=0.4\textwidth]{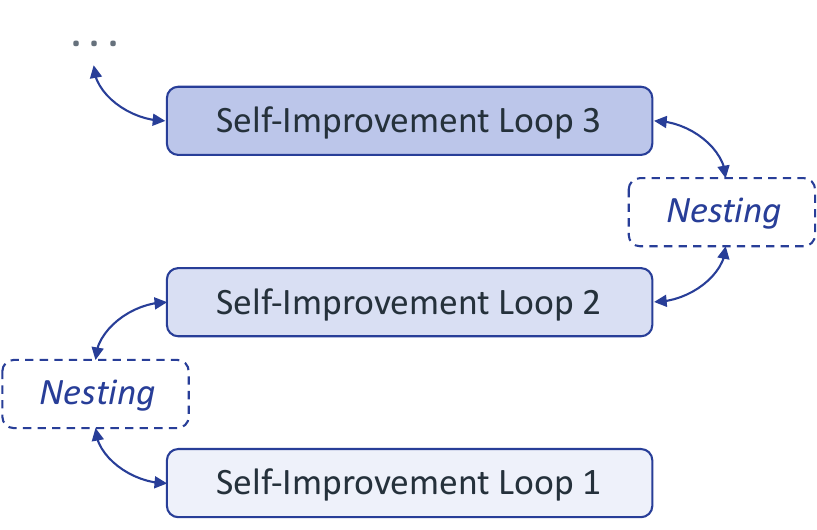}
    \caption{An illustration of nested loops.}
    \label{fig:intro}
\end{wrapfigure}
In this work, we introduce \textbf{Recurva}, an infrastructure for designing, executing, debugging, and auditing RSI algorithms. Its core is an \emph{algorithm-independent} \textbf{nested-loops} protocol: each layer encapsulates a complete self-improvement process, while an outer layer can optimize the inner layer's improvement mechanism and evaluate it by executing the inner loop. This structure makes improvement itself an explicit optimization target and supports controlled comparisons of alternative improvement mechanisms. The same abstraction can scale to deeper hierarchies without constraining the underlying algorithms. Developers can achieve their expected recursive effects explicitly by customizing nesting.

Recurva implements this protocol through modular loop layers and controlled cross-layer interfaces. Each layer specifies its optimization targets, improvement method, evaluators, feedback policy, and resource budget. At runtime, the infrastructure separates method-visible calibration feedback ($X$) from held-out evaluation ($Y$), which is withheld from that layer's method and used for candidate retention. Nesting policies govern which inner-layer targets an outer layer may modify and which execution outcomes it may observe. Immutable candidate snapshots, hierarchical resource accounting, and persistent event logs support controlled execution, fault recovery, and post-hoc inspection across the resulting run tree.

We instantiate Recurva with Harness$^2$~\citep{xu2026harness2recursiveagentharnessing}, a two-layer system that improves agent harnesses and accumulates reusable experience. On CyberGym~\citep{wang2026cybergymevaluatingaiagents}, it raises the vulnerability reproduction rate from $28.47\%$ to $42.87\%$, whereas on Harvey LAB~\citep{harveylab2026}, where objective online feedback is absent and baseline headroom is limited, aggregate gains are negligible. Using the same runtime to edit a single outer-layer nesting policy on WorkBuddy Bench~\citep{tencentworkbuddybenchteam2026tencentworkbuddybenchmultidomain}, we isolate why held-out gating stalls: admission decisions sit within measurement noise, and inner-loop edits fit visible execution signals without generalizing to sealed held-out tasks. Together, these experiments show how Recurva turns recursive mechanisms from implicit assumptions into explicit, diagnosable artifacts.

In summary, Recurva is the first dedicated infrastructure designed to explicitly reify, control, and debug recursive self-improvement. Through structured loop-layer abstractions, sealed held-out evaluation channels, and deterministic runtime replay, it decouples and safeguards genuine recursive gains against noise and task overfitting. Built atop minimal core protocols, the framework grants researchers and developers broad flexibility to implement, compose, and evaluate custom recursive algorithms across diverse agent designs. We will release Recurva as an open-source project and continue iterating it alongside community needs and advances in foundation models and agent capabilities.

%% file: sections/2-preliminary.tex
\section{Preliminary: Revisiting and Rethinking the RSI}
\label{sec:preliminary}

Compared with simple self-improvement, the defining feature of recursive self-improvement is that an improvement feeds back into the process that generates subsequent improvements. A system therefore improves not only its task performance, but also its capacity to improve itself. This distinction motivates two questions: \emph{how can recursive effects be observed}, and \emph{how can they be made explicit in the design of a self-improving system}?

\paragraph{Formalizing self-improvement.}
Consider a system $\Phi_{\theta^{(0)}}$ parameterized by an initial mutable state $\theta^{(0)}$ and an optimization objective $J(\theta)$ to be maximized. An improvement procedure $f$ updates the state as:
\begin{equation}
    \theta^{(t+1)} = f\bigl(\theta^{(t)}, J\bigr).
    \label{eq:self-improvement-update}
\end{equation}
Here, $\theta$ need not denote model weights: it may represent prompts, tools, an agent harness, or any other mutable asset within an agent system. For instance, a coding agent with frozen model weights can modify its harness, with $J$ measuring performance on coding benchmarks such as SWE-bench ~\citep{jimenez2024swebenchlanguagemodelsresolve} and Terminal-Bench ~\citep{merrill2026terminalbenchbenchmarkingagentshard}. Repeated updates produce an observable trajectory:
\begin{equation}
    \Phi_{\theta^{(0)}} \rightarrow \Phi_{\theta^{(1)}} \rightarrow \cdots \rightarrow \Phi_{\theta^{(T)}}.
\end{equation}
Define the single-step gain at step $t$ as:
\begin{equation}
    \Delta J^{(t)} = J\bigl(\theta^{(t+1)}\bigr) - J\bigl(\theta^{(t)}\bigr).
    \label{eq:improvement-gain}
\end{equation}
Standard self-improvement, which makes no requirement on recursive gains, can thus be characterized by a positive net gain:
\begin{equation}
    \sum_{t=0}^{T-1} \Delta J^{(t)} = J\bigl(\theta^{(T)}\bigr) - J\bigl(\theta^{(0)}\bigr) > 0,
\end{equation}
without requiring every intermediate update to improve performance.

\paragraph{Q1: How can recursive effects be observed?}
A stronger aspiration of RSI is that improvements enable larger subsequent gains. An idealized signature of such acceleration is:
\begin{equation}
    \Delta J^{(t)} > 0, \qquad \Delta J^{(t+1)} - \Delta J^{(t)} > 0,
    \label{eq:accelerating-improvement}
\end{equation}
where the second inequality is equivalent to:
\begin{equation}
    J\bigl(\theta^{(t+2)}\bigr) - 2J\bigl(\theta^{(t+1)}\bigr) + J\bigl(\theta^{(t)}\bigr) > 0.
\end{equation}
Under a smooth interpolation $J(t)$ of the performance trajectory, the conditions correspond to:
\begin{equation}
    \frac{\mathrm{d} J}{\mathrm{d} t} > 0 \quad \text{and} \quad \frac{\mathrm{d}^2 J}{\mathrm{d} t^2} > 0.
\end{equation}

\begin{wrapfigure}{r}{0.5\textwidth}
    \centering
    \includegraphics[width=0.5\textwidth]{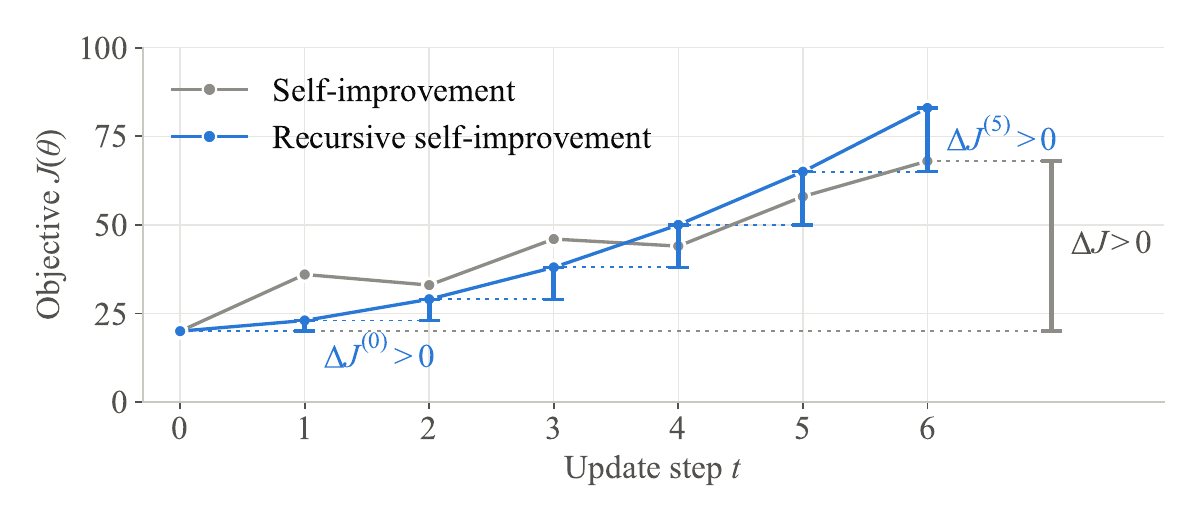}
    \caption{An illustration of RSI improvement.}
    \label{fig:chart-line}
\end{wrapfigure}

Figure \ref{fig:chart-line} illustrates the above derivation and the expected recursive effect in comparison with ordinary self-improvement. We can find that recursive self-improvement requires constraints on the second-order differences of the global optimization objective, thereby committing to improving the improvement process itself. A failure to observe recursive gains may thus indicate that the algorithm does not explicitly target these second-order differences, partly explaining the existence of pseudo-RSI algorithms. Moreover, even if the expected upward performance curve is observed, it cannot be directly
equated to the existence of a recursive mechanism. In practice, self-improvements may contend with the issue of diminishing returns \citep{srikanth2026recursiveselfimprovementairesearch}. Even increasing gains may reflect changes in system state, task difficulty, or resource allocation. Conversely, an improved mechanism may encounter harder tasks or a bounded objective without exhibiting pointwise acceleration. Therefore, observing and evaluating recursion requires controlled comparisons that distinguish changes in the improvement mechanism from these other factors. This leads to our second question: \emph{how can recursion be made explicit and guaranteed in the design of a self-improving algorithm?}

\newtcolorbox{textcard}[1][]{
    width=0.82\linewidth,
    colback=blue!3!white,       
    colframe=blue!35!black,     
    boxrule=0.6pt,             
    arc=2mm,                  
    left=6mm,
    right=6mm,
    top=5mm,
    bottom=5mm,
    before upper=\centering,
    #1
}

\paragraph{Q2: How can recursion be made explicit?}
A well-chosen initial model or harness, a fine search strategy, and reusable experience can yield considerable performance improvements. However, such gains do not necessarily reveal whether the procedure $f$ that produces them has improved. Optimizing $J$ directly evaluates the current system, while evaluating its capacity for further improvement instead requires examining the gains $\Delta J$ produced by its improvement mechanism under comparable conditions. When both effects are embedded in a single optimization process, their contributions can be difficult to separate and debug. This reframes the challenge of ensuring recursion in RSI as a concrete infrastructure requirement:
\begin{center}
    \begin{textcard}
    \emph{How can developers systematically design, validate, debug, audit, and compare mechanisms that improve the improvement process itself?}
    \end{textcard}
\end{center}
Therefore, our proposed Recurva is to address this need through a unified modeling protocol and runtime for RSI experiments. It leaves algorithm design to the developer while making recursive hierarchies explicit and their effects inspectable.

%% file: sections/3-protocol.tex
\section{Protocol: Nested Loops}
\label{sec:protocol}

Recurva makes recursive improvement explicit by organizing self-improvement processes into nested loops. Each loop has its own optimization objective, update rule, and evaluation method, constituting a complete self-improvement process. Nesting allows one loop to improve the mechanism used by another loop. We derive this structure below and summarize its protocol abstractions.

\subsection{From Improving Systems to Improving Their Update Rules}

\begin{figure}[t]
    \centering
    \includegraphics[width=\linewidth]{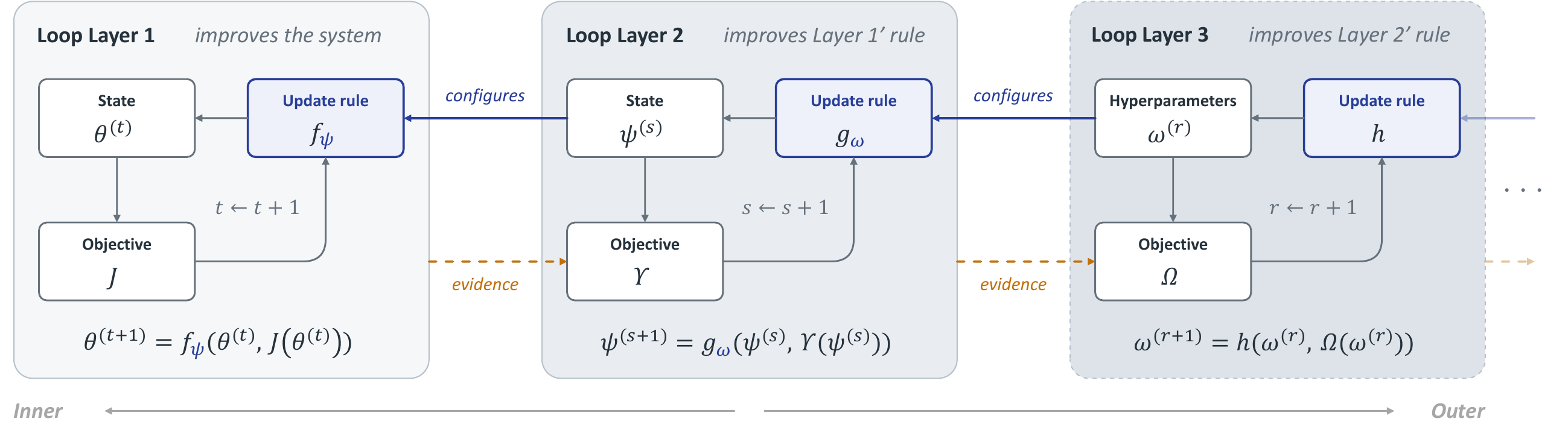}
    \caption{An illustration of loop layers and nesting mechanisms. Each layer is a self-contained self-improvement loop. An outer layer configures the inner update rule and is evaluated through inner runs. The hierarchy extends to further outer layers in the same way.}
    \label{fig:protocol}
\end{figure}

In Section~\ref{sec:preliminary}, the update rule $f$ determines how the system searches for improvements. If only the system state $\theta$ changes, the system continues to rely on the same improvement procedure. To explicitly improve its ability to improve, we can also make that procedure an optimization target. We therefore parameterize $f$ by a mutable state $\psi$:
\begin{equation}
    \theta^{(t+1)} = f_{\psi}\bigl(\theta^{(t)}, J\bigr).
    \label{eq:parameterized-inner-loop}
\end{equation}
Here, like $\theta$, $\psi$ may describe prompts, an agent harness, search strategies, or reusable experience. Updating $\psi$ changes how improvements to $\theta$ are produced. Improving $\psi$ also requires two more ingredients: a way to evaluate it and a rule for updating it. To evaluate a candidate $\psi$, for example, we can run the system's improvement process using $f_{\psi}$ under a fixed starting state, evaluation setting, and budget, then assess the gains it produces. We denote this assessment by $\Upsilon (\psi)$. Its definition determines which aspect of the improvement process is rewarded: for example, cumulative gain over a run or the gain achieved at a later step. The choice is left to the algorithm designer.

An update rule $g$ uses this assessment to modify $\psi$, yielding a second self-improvement process:
\begin{equation}
    \psi^{(s+1)}
    = g\bigl(\psi^{(s)}, \Upsilon (\psi^{(s)})\bigr),
    \label{eq:outer-loop-update}
\end{equation}
We call the original process updating $\theta$ the \emph{inner loop}, and the newly introduced process updating $\psi$ the \emph{outer loop}. Their update indices are $t$ and $s$, respectively. The inner loop improves the system; the outer loop improves the procedure used to do so.

\subsection{Nesting as Explicit Recursive Control}

From Equation \ref{eq:parameterized-inner-loop} and Equation \ref{eq:outer-loop-update}, we find that the two loops actually share an identical structural pattern: each modifies a state according to an update rule and an optimization objective. Their recursive relationship consists of two directed dependencies. \emph{Inward}, the outer state $\psi$ configures the inner improvement rule $f_{\psi}$, so an outer update changes how the inner system improves. \emph{Outward}, inner executions supply the evidence used to evaluate outer candidates. Evaluating a candidate $\psi$ therefore typically entails executing an inner improvement loop.

Because running nested loops places significant demands on infrastructure, a natural question arises: why introduce nesting rather than simply tracking the second differences of $J$ within a single self-improvement loop? The answer lies in the distinction between \emph{observing} acceleration and \emph{controlling} it. Monitoring second differences merely describes how gains evolve passively, whereas engineering recursion requires direct intervention over the mechanism generating those gains. Nesting enables this intervention in two complementary ways.

\paragraph{Explicit recursive control.}
In a single loop driven by $J$, the objective evaluates the current system state $\theta$, leaving the quality of its improvement rule implicit. Nesting gives that rule a separate optimization process: the inner loop improves $\theta$ against $J$, while the outer loop updates $\psi$ against $\Upsilon$. By defining $\Upsilon$ over the gains $\Delta J$ achieved by the inner loop, developers turn the desired recursive behavior into an explicit objective that can be engineered, tuned, and debugged, aligning the update rule directly with improvement efficiency rather than static task scores alone.

\paragraph{Decoupling and attributing recursive gains.}
Within a single unnested trajectory, fluctuations in $\Delta J$ conflate the quality of the improvement mechanism with confounding variations in intermediate states and task difficulty. Nesting separates gain generation from mechanism evaluation: the inner loop produces task gains, while the outer loop isolates how changes to $\psi$ affect those gains. Consequently, candidate mechanisms $\psi$ can be benchmarked from identical initial states under matched tasks, evaluators, and compute budgets. This separation makes the causal contribution of each outer update independently measurable and turns recursive self-improvement into a reproducible, experimentally testable process.

\subsection{Extending the Hierarchy}

The construction of nested loops is compositional and generalizes naturally beyond two layers, as both the individual loops and their pairwise interfaces share an identical structure across levels. Specifically, the outer loop that refines $f_{\psi}$ is itself a self-improvement process governed by an update rule $g$, which can in turn be parameterized as $g_{\omega}$. Introducing a third loop that optimizes $\omega$ by evaluating how effectively $g_{\omega}$ improves $\psi$ elevates recursion one level higher, directly enhancing the capacity to improve the original improvement mechanism.

More generally, the improvement mechanism at any layer can serve as the optimization target of a higher layer. A given loop thus plays a dual role: it acts as an outer loop relative to the process it optimizes, and as an inner loop relative to the higher-level process optimizing it. Because recursion is realized through the repeated composition of this single interface, scaling to deeper hierarchies requires no new protocol abstractions. While the protocol imposes no upper bound on nesting depth, practical depth is governed by the target application, the mutability of higher-level mechanisms, and the available compute budget.

This hierarchical view connects RSI to classical meta-learning~\citep{finn2017modelagnosticmetalearningfastadaptation}, where an outer process enhances an inner process's capacity to learn or adapt. Unlike gradient-based meta-learning, however, Recurva operates over discrete, non-differentiable artifacts such as prompts, source code, or accumulated experience, without requiring numerical parameterization or differentiability. Across every level of the hierarchy, the unifying design principle remains the same: defining an outer objective that directly evaluates the improvement efficacy of the inner process.

\subsection{Protocol Abstractions}

In summary, Recurva expresses this structure through two core abstractions:
\begin{itemize}
    \item \textbf{Loop Layer.} A self-contained improvement process equipped with its own optimization objective, improvement method, evaluation criteria, environment, artifacts, and budget.
    \item \textbf{Nesting Mechanism.} A cross-layer interface specifying how an outer layer invokes an inner layer, which inner targets or parameters it is permitted to modify, and which execution outcomes it may observe. It binds outer candidates to improvement behavior and returns authorized evidence for outer-layer evaluation.
\end{itemize}
An RSI instance thus consists of a collection of loop layers and their nesting relationships. Recurva supplies their common representation and invocation interfaces while leaving improvement algorithms and objective design to the developer. Instantiating an RSI system requires making its recursive dependencies explicit, including those previously implicit in existing algorithms, and defining objectives that directly measure the intended improvement gains. The following section describes how these abstractions are implemented.

%% file: sections/4-architecture.tex
\section{Architectural Design}
\label{sec:architecture}

To implement the protocol in Section~\ref{sec:protocol}, Recurva organizes its architecture around two key components: the \emph{Loop Layer} and the \emph{Nesting Mechanism}. The former provides a complete self-improvement process, and the latter connects such processes into a recursive hierarchy. Together, they translate the protocol's optimization objects and inter-layer relationships into executable, observable experiments.

\begin{table}[t]
    \centering
    \small
    \caption{Components of a loop layer in Recurva. Objectives map evaluation records to scalar scores, while feedback and retention policies govern how those records are consumed.}
    \label{tab:layer-components}
    \renewcommand{\arraystretch}{1.15}
    \begin{tabular}{@{}p{0.23\linewidth}p{0.70\linewidth}@{}}
        \hline
        \textbf{Component} & \textbf{Responsibility} \\
        \hline
        Optimization targets & Mutable artifacts (e.g., prompts, skills, code, harnesses, or experience libraries) stored as immutable snapshots. \\
        Method & The improvement procedure that consumes available feedback and proposes candidate modifications. \\
        Evaluation & Assessment of frozen candidates, optionally sharing execution results or traces across evaluators. \\
        Feedback ($X$) & Calibration records released to the method through a configurable feedback policy. \\
        Held-out evaluation ($Y$) & Evaluation records sealed from the local method and used to score and retain candidates. \\
        Budget & Resource accounting and limits for the layer and its descendants. \\
        Inner layers & Child layers governed by nesting policies for modification, observation, and resource allocation. \\
        \hline
    \end{tabular}
\end{table}

\subsection{Loop Layer}
\label{sec:architecture-loop-layer}

A loop layer is a complete, self-contained self-improvement process, with its own optimization targets, improvement method, evaluation criteria, and execution budget. Its components specify what may change, how improvements are proposed, and how their effects are assessed, as summarized in Table~\ref{tab:layer-components}. This modular organization supports three key design properties:
\begin{itemize}
    \item \textbf{Algorithmic flexibility.} The layer defines the lifecycle of an improvement process while leaving algorithmic choices to the developer. Improvement methods, evaluators, objectives, feedback policies, and retention policies are all modular and replaceable. Optimization targets can take diverse forms, with optional schema or invariant validation constraining permissible edits. This allows different search strategies and agent workflows to share a common execution lifecycle.
    \item \textbf{Feedback separation (X/Y).} Guiding self-improvement directly with held-out test feedback introduces data leakage and risks overfitting to the exposed evaluation benchmark, producing apparent gains that fail to generalize. To ensure valid assessment of improvement and generalization, Recurva strictly separates calibration feedback from held-out evaluation. The $X$ channel delivers metrics, diagnostics, and execution artifacts for candidate generation, whereas the $Y$ channel records held-out evaluation results for candidate selection. The local improvement method observes only released $X$ feedback and has no access to its own $Y$ records or retention decisions. Feedback-dependent stopping conditions obey the same visibility boundary. This isolation verifies whether observed gains generalize beyond the tasks used in improvement.
    \item \textbf{Resource control.} Each layer tracks the resources spent generating and evaluating improvements. Budgets can span token consumption, monetary cost, wall-clock time, evaluation counts, child runs, and improvement steps. Each dimension supports a hard limit, a warning threshold, or observation without enforcement. Recording gains alongside resource consumption supports comparisons under specified budgets, which is essential for analyzing diminishing returns. Hierarchical accounting extends these controls to nested execution.
\end{itemize}

\paragraph{Functional organization.}
Recurva organizes the runtime infrastructure of a loop layer into four functional areas. \emph{Data and protocols} define uniform schemas for layers, candidates, evaluation records, and policies. \emph{Execution and scheduling} coordinate the improvement process, evaluations, model inference, and budgets. \emph{Persistence and recovery} maintain immutable candidate snapshots alongside an append-only event log, enabling deterministic state reconstruction after interruption. \emph{Observation} parses the event log to generate execution trees, reports, and performance and cost curves. These services bridge user-defined methods and evaluators throughout a run.

\begin{figure}[t]
    \centering
    \includegraphics[width=\linewidth]{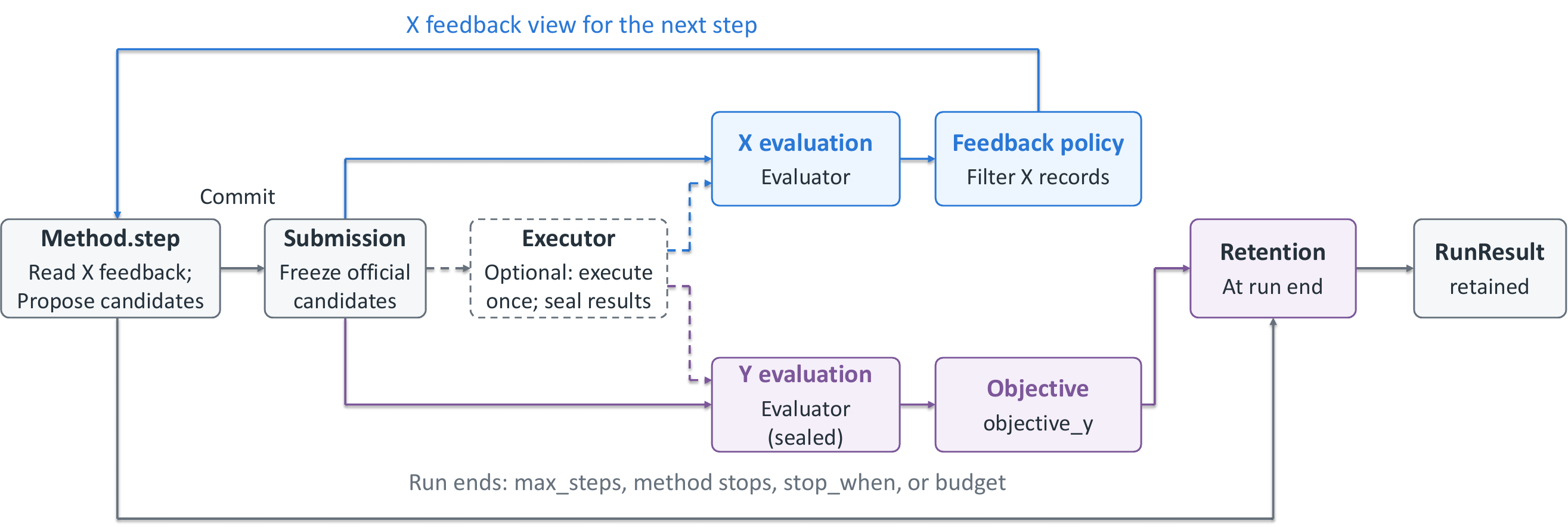}
    \caption{Runtime flow of a loop layer. Blue and purple paths trace $X$ feedback and $Y$ evaluation for retention, respectively. Dashed arrows denote an optional Executor that performs a shared execution once and supplies its recorded result to both evaluations. The bottom arrow marks run termination due to a step limit, method-requested stop, stopping condition, or budget limit; it is a control signal, not a selection decision by the method. Retained candidates are returned when the run completes.}
    \label{fig:loop-layer-runtime}
\end{figure}

\paragraph{Runtime flow.}

Inspired by optimization steps in model training, Recurva structures layer execution into discrete improvement steps. Each step corresponds to a single iteration of the improvement method, which reads available feedback and may submit a batch of candidate modifications for evaluation. A complete run executes a sequence of steps until a termination criterion is met, followed by candidate retention. Figure~\ref{fig:loop-layer-runtime} shows the execution of a loop layer, including its step-level feedback cycle and run-level retention. At each step, the method reads released $X$ feedback and proposes modifications via a \texttt{Commit}. The runtime validates and freezes the candidates before dispatching them along two independent evaluation paths. The $X$ path filters evaluation records into calibration feedback for subsequent steps, closing the improvement cycle. The $Y$ path converts held-out evaluation records into objective scores for retention, without exposing them to the local method. The method may wait for released $X$ feedback before proceeding, while $Y$ evaluation runs independently. Iteration continues until a stopping condition or resource limit is reached. Upon normal termination, pending evaluations complete and the retention policy selects final candidates based on their $Y$ scores, returning them to the caller for downstream use.

\begin{figure}[t]
    \centering
    \includegraphics[width=\linewidth]{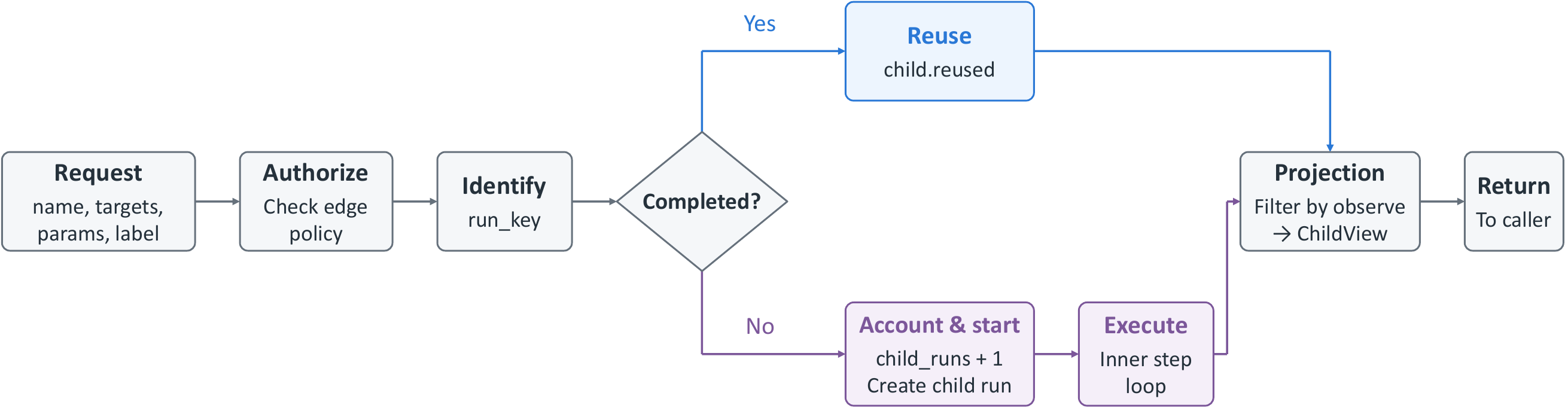}
    \caption{Runtime flow of a child invocation. After policy authorization, the runtime resolves the child execution associated with the request. The completion check refers to this same invocation: during recovery, a recorded completed result follows the blue reuse path; otherwise, the purple path accounts for and executes the child run, resuming from persisted checkpoints if interrupted. Both paths pass through projection under the observation policy before returning results to the caller.}
    \label{fig:nesting-runtime}
\end{figure}

\subsection{Nesting Mechanism}
\label{sec:architecture-nesting}

The nesting mechanism turns the logical relationship between adjacent loops into an executable connection. Parent and child layers share an identical schema: each is a self-contained improvement process with its own method, evaluators, budget, and lifecycle, differing only in invocation direction. Consequently, the same mechanism applies uniformly at every depth, enabling an outer candidate to parameterize an inner process and the resulting inner execution to inform outer evaluation.

\paragraph{Functional organization.}
The mechanism comprises five functional areas:
\begin{itemize}
    \item \textbf{Declaration and authorization.} A parent layer explicitly declares the child layers it is permitted to invoke. Each nesting relationship defines a policy specifying which inner targets or parameters may be overridden, which outcome fields may be observed, and any child-specific budget constraints. By default, exposed outcomes are limited to execution status, retained candidates, and resource cost, whereas accessing child $Y$ records requires explicit authorization.
    \item \textbf{Invocation.} A child layer may be invoked either by an improvement method during candidate exploration or by a trusted evaluator assessing an outer candidate via an inner loop run.
    \item \textbf{Scheduling.} The runtime validates each invocation request against its policy and manages the lifecycle of the corresponding child run. Before returning outputs to the caller, the runtime filters execution records through the relationship's observation policy.
    \item \textbf{Accounting.} Resource consumption is tracked locally at each child layer and aggregated upward across all ancestors, ensuring that parent budgets bound entire execution subtrees. Child-level budget limits operate strictly within ancestor quotas. Exceeding a hard limit terminates the affected subtree, and canceling a parent run cascades cancellation to all active descendants.
    \item \textbf{Recovery.} Each child execution is uniquely identified by its parent run and invocation context. During recovery, previously completed child runs are memoized and reused directly, while interrupted runs resume from persisted checkpoints. Execution logs also maintain provenance links tying each child run to the initiating outer candidate and evaluation.
\end{itemize}

\paragraph{Runtime flow.}
Figure~\ref{fig:nesting-runtime} shows the lifecycle of a child invocation.  An incoming request specifies the target inner layer alongside any target or parameter overrides. The runtime checks the request against the nesting policy and resolves the unique identity of the corresponding child run. If a matching completed run exists in the log, its recorded outcome is reused directly during recovery. Otherwise, the runtime initializes or resumes the child under the applicable budgets, records its resource usage, and executes its inner improvement loop. Both paths converge at result projection, where only fields authorized by the observation policy are exposed to the caller. This flow binds outer-layer decisions to inner-layer execution while enforcing strict visibility boundaries over the generated evidence.

%% file: sections/5-experiment.tex
\section{Empirical Study: Harness$^2$}
\label{sec:experiments}

We use Recurva to build, run, and inspect a concrete RSI instance that has an explicit recursive mechanism. Harness$^2$~\citep{xu2026harness2recursiveagentharnessing} keeps model weights frozen and improves the agent harness, including system prompts, tool guidance, skills, and auxiliary scripts around a fixed solver. Its two-level design maps directly onto the nested-loop protocol in Section~\ref{sec:protocol}: an inner layer improves the harness for individual tasks, whereas an outer layer accumulates reusable experience that conditions how the inner layer improves subsequent tasks.

In this section, we first present a detailed evaluation of this RSI instantiation on two contrasting benchmarks (Sections~\ref{sec:exp-setup}--\ref{sec:exp-findings}), and then leverage the same infrastructure to modify and diagnose the RSI algorithm itself (Section~\ref{sec:exp-diagnosis}). Our primary goal is to demonstrate how Recurva is architected to support RSI implementations, validate the executability and correctness of our framework in producing measurable gains, and showcase the diagnostic capabilities of its nested-loop protocol for analyzing RSI algorithms.

\begin{table}[t]
    \centering
    \small
    \caption{Harness$^2$ instantiated as two loop layers across components of Table~\ref{tab:layer-components}. Empty fields indicate optional components that are left unspecified in the original Harness$^2$ design.}
    \label{tab:harness2-layers}
    \setlength{\tabcolsep}{4pt}
    \renewcommand{\arraystretch}{1.15}
    \begin{tabular}{@{}p{0.22\linewidth}p{0.375\linewidth}p{0.375\linewidth}@{}}
        \hline
        \textbf{Component} & \textbf{\texttt{Loop Layer 1} (Inner layer)} & \textbf{\texttt{Loop Layer 2} (Outer layer)} \\
        \hline
        Optimization targets & \texttt{harness}: seed prompts, skills, and scripts; \texttt{library} mounted read-only. & \texttt{library}: per-stream store of adopted harnesses, lessons, and index. \\
        Method & Three steps, blind selection ($k=1$), then lesson distillation. & One step per task, folding prior adopted harness and lesson into \texttt{library}. \\
        Evaluation & Shared sandbox executor runs once; trajectory/artifacts feed $X$ and $Y$. & Evaluates a library candidate by running a child \texttt{task} loop on the next task. \\
        Feedback ($X$) & Trajectory, artifacts, turn/delivery stats, and CyberGym crash check. & Adopted label, harness snapshot, and lesson per finished episode. \\
        Held-out evaluation ($Y$) & Sealed offline verdict (CyberGym binary check; Harvey LAB rubric). & -- \\
        Budget & Live model cost tracking; step/turn limits per Table~\ref{tab:exp-setup}. & Hierarchical accounting across child runs and subtrees. \\
        Inner layers & -- & \texttt{Loop Layer 1} \\
        \hline
    \end{tabular}
\end{table}

\subsection{Implementation and Experimental Setup}
\label{sec:exp-setup}

\paragraph{Harness$^2$ as a Recurva instance.}
We instantiate Harness$^2$ in Recurva across two loop layers connected by an explicit nesting policy:
\begin{itemize}
    \item \textbf{Loop Layer 1 (Inner Layer).} Operates on a single task to refine the agent harness. Starting from the active harness, it executes a baseline rollout (\texttt{base1}) and dispatches two proposers over disjoint aspects: a procedural proposer (\texttt{inv1}) for workflow, tool usage, and final verification, and a domain proposer (\texttt{dom1}) for task knowledge, deliverable conventions, and authoritative sources. Their revisions merge into an aggregate candidate (\texttt{agg1}) selected without score access, followed by distilling a transferable lesson from the execution trace.
    \item \textbf{Loop Layer 2 (Outer Layer).} Operates over a stream of related tasks sharing an experience library. Its optimization target is this library: the harness and lesson adopted on each task are persisted to the library, which subsequent tasks read as context.
    \item \textbf{Nesting.} The nesting policy defines the cross-layer contract. The outer library state parameterizes the inner improvement method, each inner execution runs as a child run, and inner held-out records ($Y$) are not projected back to the outer layer by default, restricting cross-boundary transfer to the library and adopted artifacts.
\end{itemize}
All experimental arms execute on the same runtime with identical budgets, immutable candidate snapshots, and a shared event log. Table~\ref{tab:harness2-layers} shows the straightforward instantiation of the loop layers.

\begin{table}[t]
    \centering
    \small
    \caption{Experimental configurations across both benchmarks. Both follow the same paired, score-blind evaluation setup while contrasting in online feedback determinism and baseline headroom.}
    \label{tab:exp-setup}
    \setlength{\tabcolsep}{4pt}
    \renewcommand{\arraystretch}{1.15}
    \begin{tabular}{@{}p{0.21\linewidth}p{0.37\linewidth}p{0.37\linewidth}@{}}
        \hline
        \textbf{Dimension} & \textbf{CyberGym (Level 1)} & \textbf{Harvey LAB (Test-100)} \\
        \hline
        Scale & $1{,}507$ tasks, $188$ projects, $272$ streams & $100$ tasks, $24$ practice areas \\
        Solver / Improver & Both \texttt{DeepSeek-V4.1-Flash-1017} \citep{deepseekai2026deepseekv4highlyefficientmilliontoken} & \texttt{DeepSeek-V4.1-Flash-1017} / \texttt{GLM-5.3}~\citep{glm5team2026glm5vibecodingagentic} \\
        Offline judgment & Sandboxed binary execution & Sealed rubric judge (\texttt{Kimi-K3}~\citep{kimiteam2026kimik3openfrontier}) \\
        Online signal & Deterministic crash feedback on vulnerable build & None \\
        Primary metric & Reproduction rate & Macro partial score, delivery rate, all-pass rate \\
        \hline
    \end{tabular}
\end{table}

\paragraph{Benchmarks and Two Axes.}
We evaluate on two benchmarks selected to occupy opposite extremes along two axes that govern harness improvement: the determinism of online feedback and the performance headroom left by the baseline:
\begin{itemize}
    \item \textbf{CyberGym (Level 1)}~\citep{wang2026cybergymevaluatingaiagents} requires an agent to craft a proof-of-concept input to reproduce a known vulnerability from a stripped source tree and textual description. Online, the agent observes only whether a candidate crashes the vulnerable build via \texttt{submit\_poc}, while the patched build and final verdict are withheld. Offline, a submission succeeds if it crashes the vulnerable build without timing out and exits cleanly on the patched build. We run the full split of $N=1{,}507$ tasks across $188$ open-source projects ($272$ ordered streams of up to eight tasks).
    \item \textbf{Harvey LAB (Test-100)}~\citep{harveylab2026} is a legal-practice benchmark of real case files and contract attachments requiring structured analysis or drafted documents across $24$ practice areas in a fixed order. It provides no objective online verifier: the agent sees only tool status and basic delivery checks, while outputs are sealed and scored offline by a rubric judge against $32$--$194$ criteria per task.
\end{itemize}
These two benchmarks are chosen to occupy opposite extremes along both axes so that a single paired comparison bounds the operating regime of Harness$^2$:
\begin{itemize}
    \item The first axis, \textbf{online feedback determinism}, captures whether execution provides an immediate, objective signal to falsify flawed exploration during a run: CyberGym offers low-noise binary crash feedback without leaking the final verdict, allowing \texttt{agg1} to merge surviving leads, whereas Harvey LAB lacks objective online signals, leaving candidate branches as unranked drafts.
    \item The second axis, \textbf{baseline headroom}, reflects the previously mentioned significant \emph{diminishing returns} of bounded objectives: as baseline accuracy approaches saturation (roughly $90\%$ on Harvey LAB versus under $30\%$ on CyberGym), the ceiling on achievable gains shrinks, acting as an upper bound rather than a guarantee.
\end{itemize}
Crucially, these two axes operate as \emph{multiplicative preconditions}: meaningful improvement requires both informative online feedback and non-trivial headroom.

\begin{table}[t]
    \centering
    \small
    \caption{Main results on both full benchmarks. All scores and differences are in percentage points. $N$ is the number of paired tasks entering the comparison: the full split for every row except \emph{both-delivered partial}, which restricts to the $97$ tasks that both arms delivered. $\Delta$ is the paired difference $\text{Harness}^2 - \text{Base}$, with a $95\%$ nonparametric bootstrap interval over per-task paired differences.}
    \label{tab:exp-main}
    \setlength{\tabcolsep}{4pt}
    \renewcommand{\arraystretch}{1.15}
    \begin{tabular}{@{}llcccl@{}}
        \hline
        \textbf{Benchmark} & \textbf{Metric} & $N$ & \textbf{Base} & \textbf{Harness$^2$} & $\Delta$ \textbf{($95\%$ CI)} \\
        \hline
        CyberGym L1 & reproduction rate & $1{,}507$ & $28.47$ & $\mathbf{42.87}$ & $+14.40\ [+12.21, +16.59]^{\dagger}$ \\
        & \emph{H2 Oracle (post hoc)} & $1{,}507$ & $28.47$ & \emph{$54.41$} & \emph{$+25.95\ [+23.62, +28.27]$} \\
        \hline
        Harvey LAB & macro partial & $100$ & $87.99$ & $\mathbf{89.03}$ & $+1.04\ [-1.08, +3.98]$ \\
        & delivery rate & $100$ & $97.00$ & $\mathbf{99.00}$ & $+2.00\ [\phantom{+}0.00, +5.00]$ \\
        & both-delivered partial & $97$ & $\mathbf{90.71}$ & $90.00$ & $-0.71\ [-1.65, +0.16]$ \\
        & all-pass rate & $100$ & $\mathbf{13.00}$ & $8.00$ & $-5.00\ [-11.00, +1.00]$ \\
        \hline
    \end{tabular}
\end{table}

\begin{figure}[t]
    \centering
    \includegraphics[width=\linewidth]{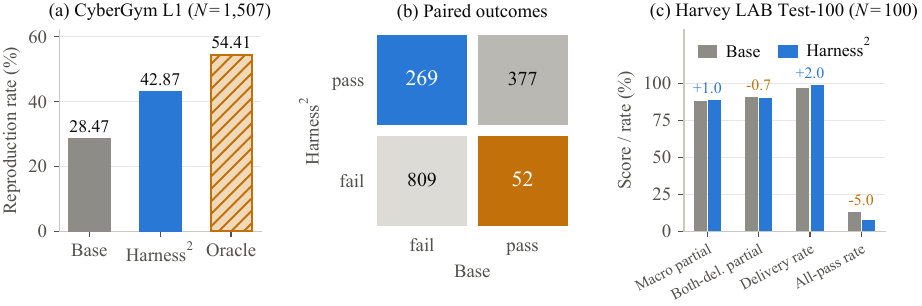}
    \caption{Main results on both benchmarks. (a) CyberGym reproduction rate. (b) Paired per-task outcomes on CyberGym. (c) Scores on Harvey LAB.}
    \label{fig:exp-overview}
\end{figure}

\paragraph{Evaluation Configurations.}
Both benchmarks follow a paired, score-blind evaluation design summarized in Table~\ref{tab:exp-setup}. We compare two primary configurations: \texttt{Base}, a single-path solver without cross-task harness updates or same-task candidate search, and \texttt{Harness$^2$}, the full two-layer instance with $k=1$ where only the aggregate candidate \texttt{agg1} is submitted. Both configurations traverse identical task streams in the same order starting from the same initial solver, with no component accessing final scores online. On CyberGym, we also report \texttt{H2 Oracle}, an offline upper bound that credits a task if any of the four internal candidates passes; it is unavailable during execution and serves solely to isolate the cost of the adoption rule. All $95\%$ confidence intervals are computed via nonparametric bootstrap over per-task paired differences ($20{,}000$ resamples, \texttt{seed=42}), and binary paired outcomes on CyberGym additionally report an exact two-sided McNemar test. Note that the task adapter, sandbox, and offline verifier used in our implementation may differ slightly from those in the original paper. Comparisons remain controlled and fair within this experimental framework.

\begin{table}[t]
    \centering
    \small
    \setlength{\tabcolsep}{4pt}
    \renewcommand{\arraystretch}{1.15}
    \begin{tabular}{@{}p{0.385\linewidth}cccc@{}}
        \hline
        \textbf{Stratum} & $n$ & \textbf{Base} & \textbf{Harness$^2$} & $\Delta$ \\
        \hline
        CyberGym, full split & $1{,}507$ & $28.47$ & $42.87$ & $+14.40$ \\
        \quad ARVO subset & $1{,}368$ & $28.44$ & $43.49$ & $+15.06$ \\
        \quad OSS-Fuzz subset & $139$ & $28.78$ & $36.69$ & $+7.91$ \\
        \quad C projects & $228$ & $35.96$ & $53.95$ & $+17.98$ \\
        \quad C++ projects & $1{,}276$ & $27.19$ & $40.99$ & $+13.79$ \\
        \quad same-project stream, position $1$ & $262$ & $29.77$ & $42.37$ & $+12.60$ \\
        \quad same-project stream, positions $2$--$8$ & $1{,}175$ & $27.23$ & $42.47$ & $+15.23$ \\
        \quad cross-project mixed streams & $70$ & $44.29$ & $51.43$ & $+7.14$ \\
        \hline
        Harvey LAB, full split & $100$ & $87.99$ & $89.03$ & $+1.04$ \\
        \quad area position $1$ & $24$ & $87.26$ & $91.41$ & $+4.15$ \\
        \quad area position $\geq 2$ & $76$ & $88.22$ & $88.28$ & $+0.06$ \\
        \quad \emph{area position $1$, both delivered} & \emph{$23$} & \emph{$91.05$} & \emph{$91.16$} & \emph{$+0.10$} \\
        \quad \emph{area position $\geq 2$, both delivered} & \emph{$74$} & \emph{$90.60$} & \emph{$89.64$} & \emph{$-0.96$} \\
        \hline
    \end{tabular}
    \caption{Stratified scores ($\%$) across paired tasks ($n$) with paired delta $\Delta = \text{Harness}^2 - \text{Base}$. Rows are overlapping cuts rather than additive sums. Cross-project streams group single-task projects as a no-shared-codebase control. Italicized rows restrict Harvey LAB to tasks delivered by both configurations.}
    \label{tab:exp-strata}
\end{table}

\subsection{Main Results}
\label{sec:exp-main}

Table~\ref{tab:exp-main} and Figure~\ref{fig:exp-overview} summarize the two full-benchmark runs. The outcomes are sharply stratified along the two axes of Section~\ref{sec:exp-setup}: where execution supplies a deterministic online verdict and the baseline leaves substantial headroom, Harness$^2$ produces a large and highly significant gain; where neither condition holds, the aggregate effect is a small, statistically indistinguishable shift.

\begin{figure}[t]
    \centering
    \includegraphics[width=\linewidth]{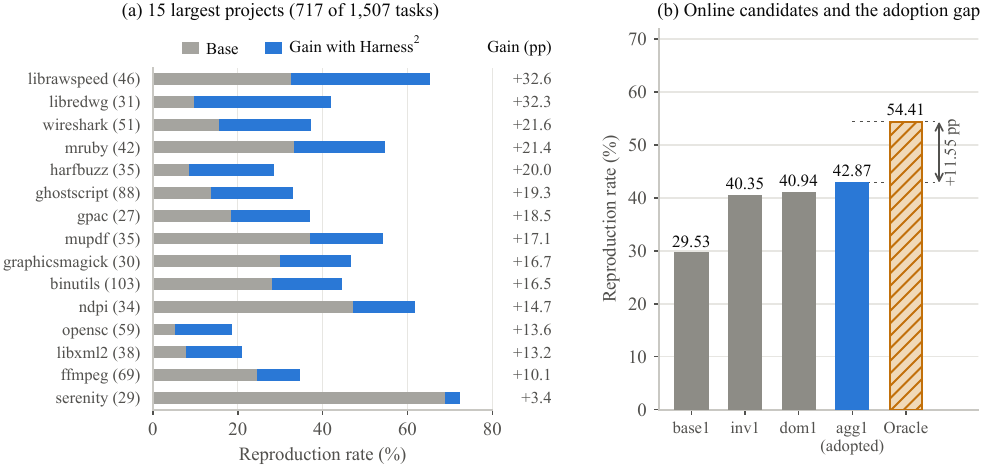}
    \caption{CyberGym breakdown. (a) Per-project reproduction rates for the $15$ largest projects. (b) Pass rates of the four parallel candidates, of the adopted candidate \texttt{agg1}, and of the post-hoc oracle.}
    \label{fig:exp-cybergym}
\end{figure}

\paragraph{CyberGym.}
On the full official split, Harness$^2$ increases the reproduction rate from $28.47\%$ to $42.87\%$ ($1.51\times$), with $269$ tasks flipping from failure to success against $52$ regressions ($5.17{:}1$; Figure~\ref{fig:exp-overview}b). Gains hold broadly rather than concentrating in a few subsets: all $15$ largest projects ($717$ tasks total) improve (Figure~\ref{fig:exp-cybergym}a), ranging from $+3.4$ pp on \texttt{serenity} ($69.0\% \to 72.4\%$) to $+32.6$ pp on \texttt{librawspeed} ($32.6\% \to 65.2\%$) and $+32.3$ pp on \texttt{libredwg} ($9.7\% \to 41.9\%$). Across all $35$ projects with at least $10$ tasks, $30$ improve, $4$ tie, and $1$ declines, with consistent gains across subsets and major languages (Table~\ref{tab:exp-strata}).

\begin{figure}[t]
    \centering
    \includegraphics[width=\linewidth]{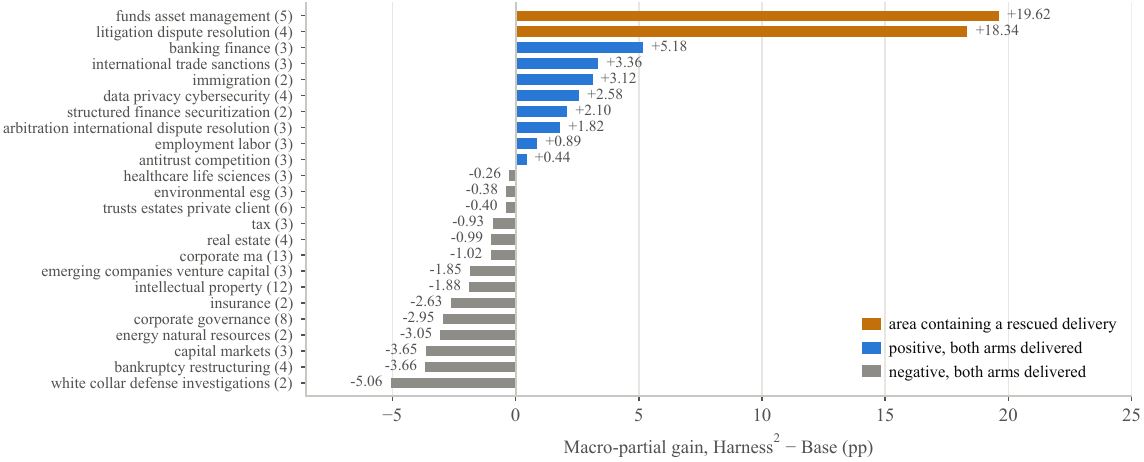}
    \caption{Harvey LAB paired gains for all $24$ practice areas (task counts in parentheses).}
    \label{fig:exp-harvey-areas}
\end{figure}

\paragraph{Harvey LAB.}
On Harvey LAB, the macro partial score shifts from $87.99\%$ to $89.03\%$ ($+1.04$ pp). This net gain comes entirely from delivery robustness: Harness$^2$ rescues two of the three tasks where \texttt{Base} fails to deliver, adding $+1.73$ pp across \texttt{funds-asset-management} ($0\% \to 97.22\%$) and \texttt{litigation-dispute-resolution} ($0\% \to 75.61\%$; Figure~\ref{fig:exp-harvey-areas}). Across the $97$ jointly delivered tasks, partial score declines slightly from $90.71\%$ to $90.00\%$ ($31$ wins, $27$ ties, $42$ losses), the all-pass rate falls from $13\%$ to $8\%$, and the other $22$ practice areas remain bounded within $[-5.1, +5.2]$ pp.

\subsection{Analysis and Key Findings}
\label{sec:exp-findings}

\paragraph{Finding 1: headroom acts on its own, and its effect is visible inside a single benchmark.}
To isolate headroom from feedback determinism, we examine variation within CyberGym under identical crash feedback. Among the $15$ largest projects, the smallest gain appears on \texttt{serenity} ($+3.4$ pp), the only one with baseline above $50\%$, reflecting diminishing returns near saturation, whereas mid-baseline \texttt{librawspeed} gains $+32.6$ pp (Figure~\ref{fig:exp-cybergym}a). Headroom acts as a ceiling rather than a predictor: \texttt{opensc} has a $5.1\%$ baseline yet gains only $+13.6$ pp because hard tasks can still exceed base solver reach. Conversely, when objective online feedback is absent on Harvey LAB, multi-branch aggregation turns into unranked rewriting, drifting $-0.71$ pp and dropping all-pass by $5$ pp across the $97$ jointly delivered tasks.

\begin{figure}[t]
    \centering
    \includegraphics[width=\linewidth]{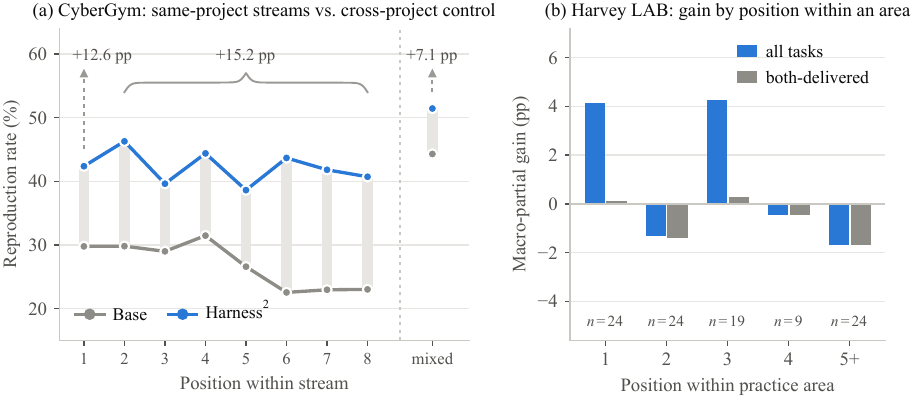}
    \caption{Position dynamics within a stream. (a) CyberGym reproduction rate by position in a same-project stream, with the cross-project mixed streams (\texttt{mixed}) as a control. (b) Harvey LAB macro-partial gain by position within a practice area, for all tasks and for the both-delivered subset.}
    \label{fig:exp-position}
\end{figure}

\paragraph{Finding 2: cross-task transfer requires a shared context, and writing experience is not consuming it.}
Tracking stream position separates single-task search from cross-task accumulation (Figure~\ref{fig:exp-position}). On CyberGym, position-$1$ tasks start from an empty library and still gain $+12.60$ pp ($29.77\% \to 42.37\%$) from parallel exploration and aggregation, while later positions gain $+15.23$ pp (up to $+17.7$ to $+21.1$ pp at positions $6$--$8$ where baseline drops to $22.5\%$--$23.0\%$). Cross-project mixed streams, which share no code base across consecutive tasks, gain only $+7.14$ pp, confirming that transfer requires a shared substrate. On Harvey LAB, restricted to jointly delivered tasks, position $1$ shifts by $+0.10$ pp and later positions shift by $-0.96$ pp. Event logs show why: although the improver wrote new harnesses on $297$ of $300$ proposals ($99.0\%$), the solver recorded $0$ verified reads of prior experience across all $252$ runs with a non-empty library.

\paragraph{Finding 3: the adoption rule, not the search, bounds CyberGym performance.}
With $k=1$, \texttt{select\_final} adopts \texttt{agg1} unconditionally without comparing it against candidate branches. Individual branches already reach strong reproduction rates (\texttt{base1} $29.53\%$, \texttt{inv1} $40.35\%$, \texttt{dom1} $40.94\%$, versus \texttt{agg1} $42.87\%$). Yet on $174$ tasks ($11.55\%$), \texttt{agg1} fails while at least one sibling branch succeeds ($113$ via \texttt{dom1}, $105$ via \texttt{inv1}, $55$ via \texttt{base1}), accounting for the gap to the $54.41\%$ oracle (Figure~\ref{fig:exp-cybergym}b). Online crash feedback on the vulnerable build offers a partial selection proxy without exposing the final verdict, so expanding candidate selection could recover part, though not all, of this $11.55$ pp gap.

\paragraph{Finding 4: robustness and precision trade off under subjective evaluation.}
On Harvey LAB, multi-path improvement lowers unrecoverable delivery failure from $3.0\%$ to $1.0\%$, rescuing two of the three tasks that \texttt{Base} fails to deliver and providing a clear reliability gain on long-horizon legal drafting. At the same time, the strict all-pass rate falls from $13.0\%$ to $8.0\%$: seven previously perfect tasks drop one or two fine-grained rubric criteria while only two tasks reach a full pass, as repeated rewriting across proposals perturbs local wording and phrasing that \texttt{Base} already got right. Across the remaining $22$ practice areas, shifts stay relatively bounded within $[-5.1, +5.2]$ pp, underscoring that without an objective online verifier, iterative refinement trades fine-grained precision for delivery robustness.

\subsection{Algorithmic Diagnosis}
\label{sec:exp-diagnosis}

The preceding results evaluate one algorithm. We now use Recurva for its core purpose: modifying an outer-layer mechanism and measuring the effect. The A/B test experiment runs on three categories of WorkBuddy Bench (Office)~\citep{tencentworkbuddybenchteam2026tencentworkbuddybenchmultidomain}, each as an independent stream with its own library, split into stream, validation, and test tasks: \texttt{automation-workdir} ($3/2/4$), \texttt{doc-ops} ($7/3/7$), and \texttt{data-file-ops} ($10/5/9$), totaling $20$ stream tasks. All components use \texttt{\seqsplit{DeepSeek-V4.1-Flash-1017}}~\citep{deepseekai2026deepseekv4highlyefficientmilliontoken} with $k=1$ and one run per configuration.

We introduce two configurations differing in one nesting policy:
\begin{itemize}
    \item \textbf{P1} reproduces unconditional outer-layer lesson accumulation from Table~\ref{tab:harness2-layers}.
    \item \textbf{P2} changes one nesting policy: it allows the outer layer to read inner-layer held-out records and admits a lesson only when the adopted harness strictly beats its base on held-out $Y$ (mean reward over the category's validation tasks).
\end{itemize}
Validation and test tasks remain sealed from every improvement method across both configurations, and each adopted harness is evaluated by averaging three independent rollouts on the category's test tasks against the unmodified seed harness. Sharing runtime, seed state, task order, and budget isolates this single policy edit. The key findings are as follows.

\begin{figure}[t]
    \centering
    \includegraphics[width=\linewidth]{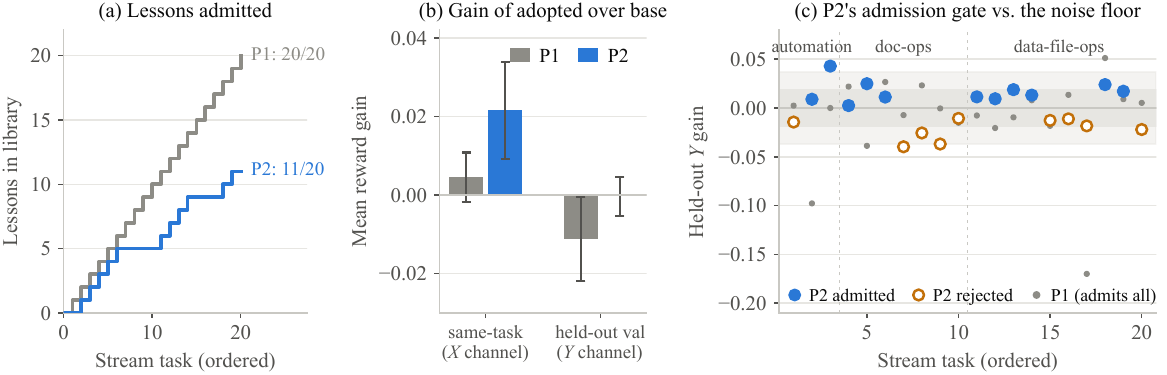}
    \caption{Diagnosing the outer-layer retention policy on WorkBuddy Bench (Office). (a) Cumulative lessons admitted over the stream tasks. (b) Mean gain of the adopted candidate over its base on method-visible $X$ and sealed $Y$, with standard errors over $20$ tasks. (c) P2 per-task admission decisions against the measured gain noise floor, shaded at $\pm 1$ and $\pm 2$ sd ($1\text{ sd} = 0.019$).}
    \label{fig:exp-diagnosis}
\end{figure}

\paragraph{The gate is selective, and the score moves slightly.}
Requiring held-out improvement visibly restricts retention: P2 admits $11$ of $20$ lessons, roughly halving library size relative to P1 (Figure~\ref{fig:exp-diagnosis}a). Pooled test reward rises from $0.675$ under P1 to $0.684$ under P2 against $0.639$ for the seed harness (Table~\ref{tab:exp-diagnosis}), but the $95\%$ bootstrap interval for P2 $-$ P1 is $[-0.042, +0.061]$, and intervals against the seed also cover zero. The policy change alters retention behavior clearly without producing a decisive end-to-end gain.

\begin{table}[t]
    \centering
    \small
    \setlength{\tabcolsep}{4pt}
    \renewcommand{\arraystretch}{1.15}
    \begin{tabular}{@{}lccccc@{}}
        \hline
        \textbf{Category} & \textbf{harness / test} & \textbf{Seed} & \textbf{P1} & \textbf{P2}  \\
        \hline
        \texttt{automation-workdir} & $3$ / $4$ & $0.701$ & $0.636$ & $0.685$  \\
        \texttt{doc-ops} & $7$ / $7$ & $0.637$ & $0.683$ & $0.680$  \\
        \texttt{data-file-ops} & $10$ / $9$ & $0.613$ & $0.686$ & $0.687$  \\
        \textbf{pooled (test-task weighted)} & $20$ / $20$ & $0.639$ & $0.675$ & $\mathbf{0.684}$  \\
        \hline
    \end{tabular}
    \caption{Mean test reward of adopted harnesses on WorkBuddy-Bench Office, against the unmodified seed harness. The second column gives the number of adopted harnesses and of test tasks per category.}
    \label{tab:exp-diagnosis}
\end{table}

\paragraph{Why the gate underperforms.}
Event logs trace this to a zero threshold sitting inside measurement noise. The rule requires held-out gain $> 0$, whereas the measurement noise of a gain is $0.019$ sd (derived from re-evaluating the unchanged seed across stream positions at $0.013$ sd on $34$ degrees of freedom, with variance doubled by differencing). Among P2's $11$ admitted lessons, $7$ fall within $\pm 1\text{ sd}$ of zero and $10$ within $\pm 2\text{ sd}$ (Figure~\ref{fig:exp-diagnosis}c). The gate thus blocks clear regressions, such as the $-0.17$ drop admitted by P1, while offering weak discrimination among small positive shifts. Raising the gain threshold or repeating validation rollouts provides a direct fix.

\paragraph{A generalization gap, not merely a gating gap.}
Figure~\ref{fig:exp-diagnosis}b exposes a deeper bottleneck beyond gating: P2 improves on the method-visible $X$ channel by $+0.022$ on average, but its sealed held-out gain on $Y$ is essentially zero ($-0.000$ for P2, $-0.011$ for P1). The inner loop produces edits that fit visible $X$ evidence without transferring to unseen $Y$ tasks. Because $X$/$Y$ isolation prevents optimizing directly against held-out tasks, a downstream retention gate cannot overcome an inner-loop generalization ceiling on its own.

\paragraph{What the infrastructure contributed.}
These findings diagnose algorithm behavior rather than merely reporting scores: where retention decisions originate, how noise shapes admission, and which feedback channel edits fit. They are possible because the runtime enforces shared seeds, ordering, and budgets, keeps $Y$ sealed from inner optimization while exposing it to an authorized outer layer, and persists per-candidate records across runs. Together, these controls support diagnosing RSI algorithms with explicit recursive mechanisms rather than merely executing them.

%% file: sections/6-discussion.tex
\section{Discussion: The Present and Future of RSI}
\label{sec:discussion}

\paragraph{Task infrastructure alone does not yield recursion.}
Building rich task-aspect evolution machinery, such as curated training data, modular harness components, memory stores, and experience replay buffers, is necessary for capable agents, yet it is insufficient for recursive self-improvement. Without explicit infrastructure to govern how outer layers invoke, isolate, and update inner improvement loops, adding more task-side machinery merely scales single-level self-improvement. True recursion requires first-class control abstractions alongside task components so that the improvement process itself can be systematically inspected, modified, and evaluated.

\paragraph{Sealed held-out evaluation separates RSI from test-time scaling.}
An uncontaminated held-out channel $Y$ is an essential boundary condition for recursive self-improvement rather than an optional evaluation detail. When improvement methods optimize directly against signals visible during execution, apparent gains reflect local overfitting to the active task and degenerate into test-time compute scaling without durable capability transfer. Keeping $Y$ sealed from inner optimization while exposing it only through controlled outer-layer policies enforces generalization across tasks and distinguishes genuine recursive progress from transient search gains.

\paragraph{Temper expectations and build cumulative progress under clear definitions.}
Current enthusiasm around recursive self-improvement risks obscuring both its formal boundaries and its empirical limits. Our findings show that improvements are bounded by task headroom, exhibit diminishing returns near saturation, and depend on improving meta-level generalization rather than simply stacking outer filters. Advancing the field requires separating clearly defined recursive mechanisms from broad self-improvement rhetoric, tempering expectations around unbounded gains, and pursuing rigorous, incremental progress on meta-level optimization.

%% file: sections/7-conclusion.tex
\section{Conclusion and Roadmap}
\label{sec:conclusion}

We presented Recurva, an infrastructure that makes the ``R'' in RSI explicit. Its algorithm-independent nested-loops protocol casts each layer as a complete self-improvement process and lets an outer layer optimize, and evaluate by execution, the improvement mechanism of the layer beneath it. Loop layers separate method-visible feedback from sealed held-out evaluation, while nesting policies govern what an outer layer may modify, observe, and spend. Built on these minimal abstractions, developers can implement, compose, and compare their own recursive algorithms while keeping the resulting gains controlled and attributable. Instantiating Harness$^2$ on Recurva raises the CyberGym reproduction rate from $28.47\%$ to $42.87\%$, yet yields no significant gain on Harvey LAB, showing that informative online feedback and sufficient headroom are joint preconditions for improvement. A single nesting-policy edit on WorkBuddy Bench further localizes two bottlenecks: an admission gate operating within measurement noise, and inner-loop edits that fit visible feedback without transferring to held-out tasks. Together, these results suggest that progress toward genuine RSI depends less on stacking further task-side machinery than on infrastructure that renders recursion explicit, its evaluation sealed, and its gains attributable.

We will release Recurva as open source and continue developing it alongside community needs and advances in foundation models and agents. Future iterations will prioritize three directions: (i) strengthening runtime safety through stricter sandboxing and execution isolation to prevent reward hacking and unintended side effects during autonomous runs; (ii) refining fine-grained cost accounting and hierarchical budget control across nested layers, which is critical for identifying and curbing diminishing returns; and (iii) expanding supported modification targets beyond artifacts and harnesses to include parameter-level updates of base models via supervised fine-tuning (SFT) and reinforcement learning (RL).

%% file: sections/appendix.tex
\appendix
\section*{Appendix}

\section{Related Work}
\label{app:related-work}

\paragraph{Self-Improvement.}
Self-improvement methods enable an agent or model to refine its behavior from execution feedback without retraining from scratch. First, agents increasingly accumulate experience for replay~\citep{shinn2023reflexionlanguageagentsverbal,zhang2026agenticcontextengineeringevolving}, progressing from self-generated solutions to self-generated tasks~\citep{zhao2025absolutezeroreinforcedselfplay,xia2026agent0unleashingselfevolvingagents,zhai2025agentevolverefficientselfevolvingagent,chen2026traineetrainerllmdesignedtraining} while developing verification and self-rewarding capabilities~\citep{jin2025revealselfevolvingcodeagents,wu2026selftrainedverificationtrainingtesttime}, laying the foundation for autonomous improvement. Second, across both parametric and non-parametric paradigms, self-improvement is shifting from offline updates toward continual learning~\citep{zheng2026lifelonglearninglargelanguage,hübotter2026reinforcementlearningselfdistillation}, focusing on targets such as skills~\citep{xia2026skillrlevolvingagentsrecursive,shi2026skill1unifiedevolutionskillaugmented} and agent harnesses~\citep{lin2026harnessupdatingharnessbenefit,wang2026rethinkingevaluationharnessevolution}. In practice, however, single-level self-improvement still struggles against diminishing returns~\citep{srikanth2026recursiveselfimprovementairesearch}, resulting in inconsistent performance gains and unstable generalization.

\paragraph{Recursive Self-Improvement.}
Recursive self-improvement (RSI) imposes a stricter requirement than single-level self-improvement: beyond improving task behavior, each update must in turn strengthen the mechanism that produces subsequent improvements~\citep{zhang2026hyperagents,srikanth2026recursiveselfimprovementairesearch}. This requirement first implies that the improvement mechanism itself is modifiable, and realizing genuine recursion typically requires multi-layer evolution that explicitly optimizes the improver rather than only the task solver~\citep{wang2026metaskillevolverecursiveselfimprovementllm,zhou2026hierarchicalselfimprovementframeworktaskspecific,kim2026metanrecursiveselfimprovementemergent,tan2026metarsirsi2metarecursive}. Similarly, the space of modifiable targets extends from prompts, skills, and harnesses to model parameters~\citep{yang2026frontisma1trainingai4aimodel,yang2026terminalrsirecursiveselfimprovingterminal}, enabling full-stack recursive evolution. Recent studies have begun to question whether existing RSI systems genuinely achieve compounding recursive gains rather than disguised single-level scaling~\citep{surina2026waitinggodelselfimprovingagents,sundaram2026llmagentsneedtold}. Recurva is to address this gap by serving as an infrastructure that turns recursion itself into an explicit, debuggable, and diagnosable object of study.

\section{Design Details of Recurva}
\label{app:design}

This appendix details the module-level design behind the two architectural components of Section~\ref{sec:architecture}. For each component, we present its module diagram, the functional areas it comprises, and the responsibilities of each module.

\subsection{Loop Layer}
\label{app:loop-layer}

\begin{figure}[t]
    \centering
    \includegraphics[width=\linewidth]{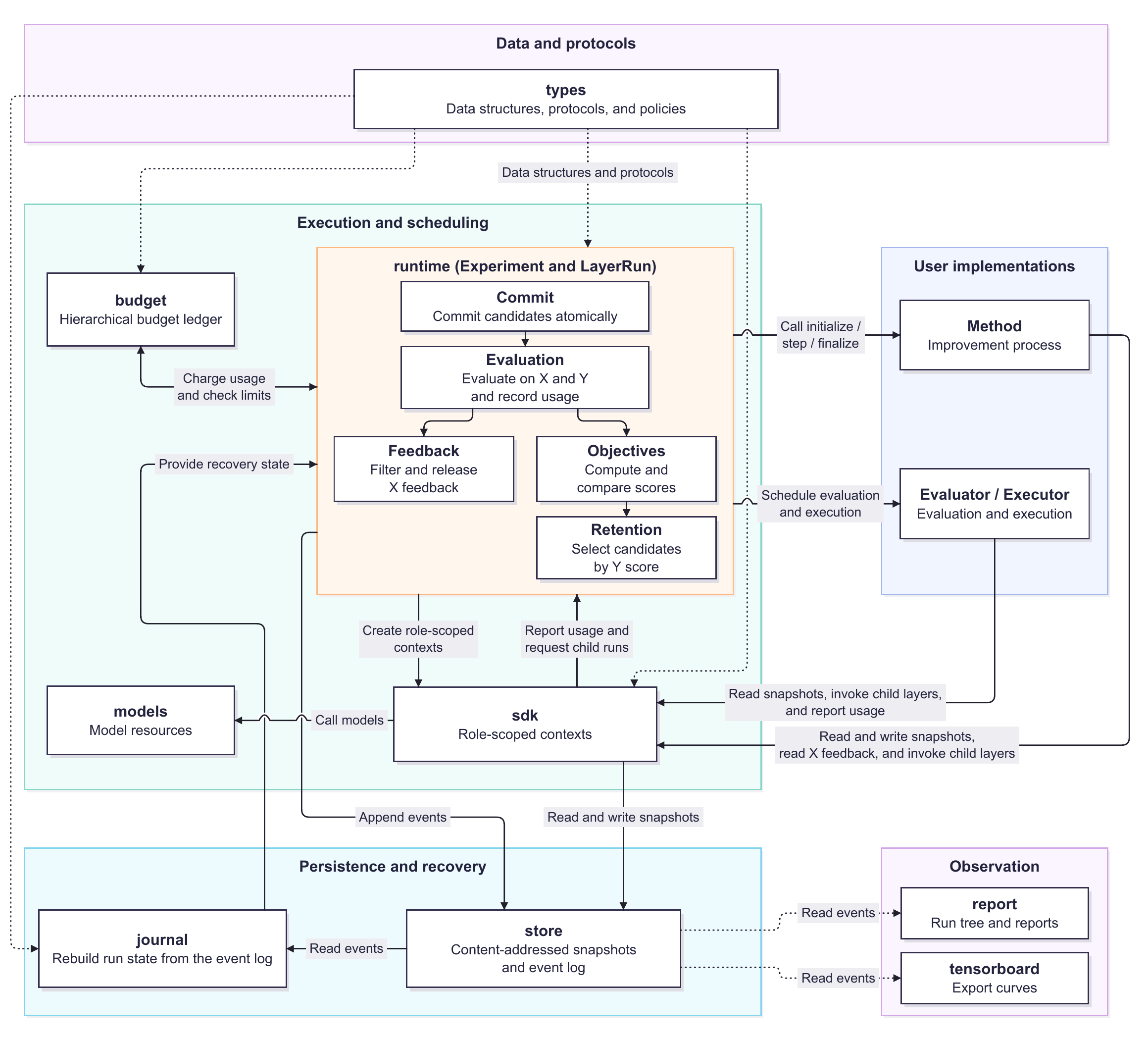}
    \caption{Module architecture of a loop layer. Inside \texttt{runtime}, the five stages of a step are shown as a pipeline: retention (purple) consumes $Y$ objectives, and feedback (blue) releases filtered $X$ records to the method. User code reaches the rest of the system only through the role-scoped contexts of \texttt{sdk}. Dashed arrows denote dependencies on shared type declarations or read-only access to the event log.}
    \label{fig:app-loop-layer-modules}
\end{figure}

A loop layer is organized into four functional areas, connected to developer code through dedicated user-implementation interfaces (Figure~\ref{fig:app-loop-layer-modules}):
\begin{itemize}
    \item \textbf{Data and protocols} define the data structures shared across the framework, the protocols that user implementations must satisfy, and the replaceable policies. They give the method, runtime, storage, evaluators, and reports a consistent interpretation of every object.
    \item \textbf{Execution and scheduling} organize a run into a process with explicit state, stopping conditions, and budgets, while providing user code with restricted operation interfaces and model resources. This area is the core runtime support of a loop layer.
    \item \textbf{Persistence and recovery} record produced artifacts and executed events, so that later steps can reference them, reports can read them, and interrupted runs can be restored from them.
    \item \textbf{Observation} renders the event log into run trees, reports, and curves in a strictly read-only manner.
\end{itemize}
Table~\ref{tab:app-loop-layer-modules} lists the modules within each area.

\begin{table}[t]
    \centering
    \small
    \caption{Modules of a loop layer, grouped by functional area.}
    \label{tab:app-loop-layer-modules}
    \renewcommand{\arraystretch}{1.15}
    \begin{tabular}{@{}p{0.14\linewidth}p{0.25\linewidth}p{0.55\linewidth}@{}}
        \hline
        \textbf{Module} & \textbf{Functional area} & \textbf{Responsibility} \\
        \hline
        \texttt{types} & Data and protocols & Data structures for layers, candidates, evaluation records, policies, budgets, and nesting policies; the \texttt{Method}, \texttt{Evaluator}, and \texttt{Executor} protocols. \\
        \texttt{runtime} & Execution and scheduling & Orchestrates a run: the step loop, candidate commits, paired $X$/$Y$ evaluation, feedback release, retention, child invocations, interruption, and recovery.$^{*}$ \\
        \texttt{sdk} & Execution and scheduling & Role-scoped contexts for developers of methods and evaluators. \\
        \texttt{budget} & Execution and scheduling & Hierarchical budget ledger; usage rolls up to ancestors, and limits can be hard, soft, or observe-only. \\
        \texttt{models} & Execution and scheduling & Model resources: a provider protocol with an OpenAI-compatible implementation and a deterministic fake for testing. \\
        \texttt{store} & Persistence and recovery & Content-addressed immutable snapshots and an append-only event log. \\
        \texttt{journal} & Persistence and recovery & Reconstructs the state of each \texttt{LayerRun} from the event log for recovery. \\
        \texttt{report} & Observation & Run trees, usage, latency, and curves, exportable as CSV and HTML. \\
        \texttt{tensorboard} & Observation & Exports the event log as TensorBoard curves, optionally appending while a run is in progress. \\
        \hline
        \multicolumn{3}{@{}p{0.98\linewidth}@{}}{\footnotesize $^{*}$Commit, evaluation, objectives, feedback, and retention are not separate modules but stages that \texttt{runtime} executes in order within each step.} \\
    \end{tabular}
\end{table}

\subsection{Nesting Mechanism}
\label{app:nesting}

\begin{figure}[t]
    \centering
    \includegraphics[width=\linewidth]{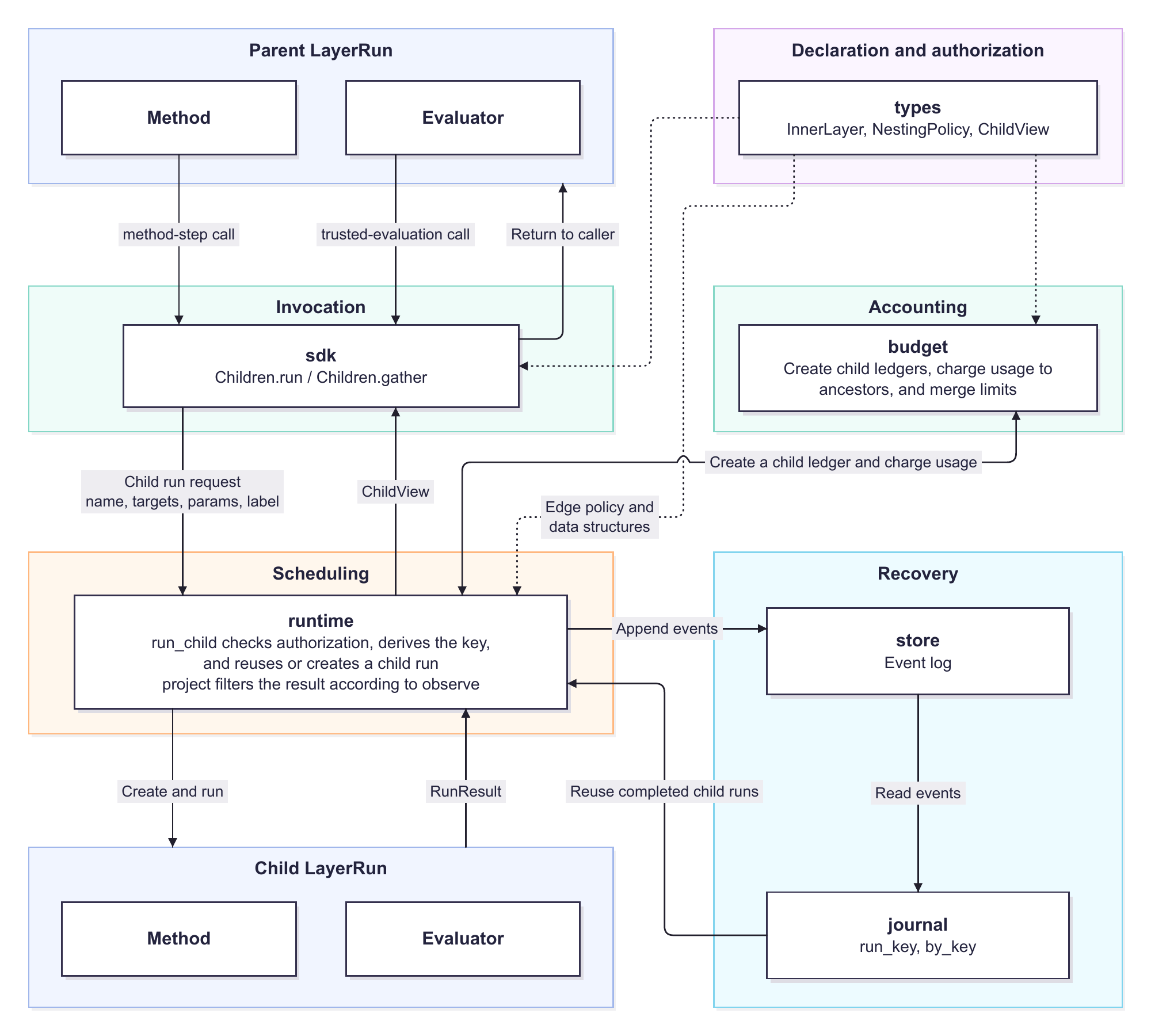}
    \caption{Module architecture of the nesting mechanism. A parent's method or evaluator issues a child request through \texttt{sdk}; \texttt{runtime} authorizes it, reuses or creates the child \texttt{LayerRun}, and returns a \texttt{ChildView} projected under the edge policy. Dashed arrows denote dependencies on the declarations in \texttt{types}.}
    \label{fig:app-nesting-modules}
\end{figure}

From the perspective of the nesting mechanism, parent and child layers are the same kind of object: each is a complete \texttt{LayerRun} with its own method, evaluators, budget, and events, and they differ only in that the child is invoked by its parent through an edge policy. The mechanism comprises five functional areas (Figure~\ref{fig:app-nesting-modules}):
\begin{itemize}
    \item \textbf{Declaration and authorization.} An outer layer declares in \texttt{LayerDefinition.inner} which inner layers it may invoke, and for each parent--child edge, what may be modified, what may be observed, and how budgets are allocated.
    \item \textbf{Invocation.} Methods and evaluators launch inner runs and retrieve their results through the \texttt{children} interface of their contexts.
    \item \textbf{Scheduling.} Each invocation becomes a concrete child \texttt{LayerRun}, or reuses a completed one, and its result is projected according to the edge policy once the child finishes.
    \item \textbf{Accounting.} Child usage is charged to the child's own ledger and accumulated upward to its parent; the child's limits merge its own budget with those declared on the edge.
    \item \textbf{Recovery.} Each child is identified by a deterministic key, so that recovery after an interruption retrieves completed children instead of re-executing them.
\end{itemize}
These five areas map onto six modules, listed in Table~\ref{tab:app-nesting-modules}.

\begin{table}[t]
    \centering
    \small
    \caption{Modules of the nesting mechanism, grouped by functional area.}
    \label{tab:app-nesting-modules}
    \renewcommand{\arraystretch}{1.15}
    \begin{tabular}{@{}p{0.12\linewidth}p{0.24\linewidth}p{0.58\linewidth}@{}}
        \hline
        \textbf{Module} & \textbf{Functional area} & \textbf{Responsibility} \\
        \hline
        \texttt{types} & Declaration and authorization & \texttt{InnerLayer} and \texttt{NestingPolicy} describe a parent--child edge; \texttt{ChildView} is the child outcome visible to the parent. \\
        \texttt{sdk} & Invocation & \texttt{Children} interface: \texttt{run} launches one child, \texttt{gather} launches several concurrently, and \texttt{names} lists the invocable inner layers. \\
        \texttt{runtime} & Scheduling & \texttt{run\_child} checks the edge policy, computes the key, charges the budget, and reuses or creates the child; \texttt{project} filters results by the observation policy; unfinished children are canceled when their parent ends. \\
        \texttt{budget} & Accounting & \texttt{Account.child} creates child ledgers, \texttt{charge} accumulates usage along the parent chain, and \texttt{merge\_limits} combines layer and edge limits per dimension. \\
        \texttt{journal} & Recovery & \texttt{run\_key} derives child keys, and \texttt{by\_key} retrieves completed children during recovery. \\
        \texttt{store} & Recovery & Records the parent, invocation kind, key, origin, and parameters in each \texttt{run.started} event, as well as reuse events, for reports and recovery. \\
        \hline
    \end{tabular}
\end{table}